# From rules to prompts: a preliminary evaluation of a local large language model pipeline for evidence retrieval in patient-safety incident review

Geir Thore Berge[1,*], Tor Oddbjørn Tveit[1]

[1] *Sørlandet Hospital Trust, Kristiansand, Norway*

*Corresponding author: Geir Thore Berge, gtb@sshf.no

Short title: From rules to prompts in incident review

---

## Abstract

**Background:** Evaluating patient-safety incident reports requires clinical reviewers to search electronic health records that often contain hundreds or thousands of free-text clinical notes. Our earlier Information System for Clinical Concept Searching (ICCS) addressed a related concept-search task with an engineered hybrid framework of unsupervised word embeddings, semi-supervised vocabularies and 35 deterministic rules. At the time, large language models (LLMs) were considered unsuitable for this purpose because of patient-privacy constraints, high computing costs, limited interpretability, and insufficient retrieval precision and recall. Since then, advances in reasoning language models, dense retrieval, and capable open-weight models have substantially changed clinical information processing. This preliminary study evaluates whether an instruction-driven prompt architecture running on local open-weight models can replace extensive vocabulary and rule engineering for evidence retrieval in incident review.

**Methods:** We developed an automated pipeline that runs entirely on a single on-premises server. It converts incident reports into structured search queries, retrieves candidate notes by hybrid search, lets two independently trained open-weight language models (Qwen3.8-27B as primary and Gemma 4 26B as second model) judge each candidate document in full, and extracts supporting evidence sentences verbatim. For this preliminary study, a reference standard covering 21 incident cases (3,411 de-identified intensive care notes) was generated with an open-weight medical language model (MedGemma 27B) and supplemented by random control samples; the study is reported following STARD 2015. Both authors independently verified a case-stratified random sample of 69 of the 138 must-show labels and set the case verdicts, with disagreements resolved by consensus. A more comprehensive evaluation has been planned for the next iteration. Recall over the entire record was estimated for 31 system configurations, with four open-weight models tested in the primary role, using a stratified Horvitz–Thompson estimator.

**Results:** Retrieval captured all known must-show documents; losses occurred primarily at the stage where the language models judged document relevance. In a pre-specified error analysis, no score threshold could replace the fixed candidate depth without losing must-show documents. Those lost first were short reports relevant only by inference. Additionally, 48% of the generated query terms did not occur in the patient's record. Finally, none of the five tested modifications improved retrieval. The standard configuration retrieved a mean of 54.6 out of 162 notes per case, with an estimated recall of 97.2% (95% CI 96.7–99.1%) and a precision of 44.6% (95% CI 36.7–53.6%). The authors confirmed 65 of 69 sampled must-show labels (94.2%) by consensus. Because the control samples were small, the conservative recall bound was 65.7%. Reading full documents rather than excerpts increased recall from 73.6% to 83.9%, and combining two models of different lineage raised it to 97.2%. Prompt rules keyed to specific note types lowered recall by approximately 40 percentage points. The high recall came at a cost: more than half of the documents shown were not must-show, and processing took a mean of 8.4 minutes per case. The suggested case verdict agreed with the authors' consensus verdict in 17 of 21 cases ($\kappa = 0.39$), compared with 16 of 21 for always answering that the incident occurred; the small sample had too little statistical power to demonstrate an advantage. With DeepSeek-V4.1-Flash in the primary role, recall reached 95.6% without a second model, at a precision of 51.5%, but case verdicts agreed with the authors less often (14 of 21 cases).

Conclusions: In this preliminary study, a concise behavioral prompt running on local open-weight models replaced much of the vocabulary and rule engineering of an earlier hybrid system and achieved high estimated recall with fully auditable, verbatim evidence, without patient data leaving the hospital infrastructure. Low precision, processing latency, and the reliability of automated case verdicts remain unresolved. For recurring, predefined clinical concepts, specialized hybrid architectures remain faster, more precise, and deterministic. The findings rest on a small sample and a model-generated reference standard. An expanded 70-case evaluation with fine-tuned local cross-encoders for high-precision filtering and a head-to-head comparison with ICCS on its original allergy task are planned.

## Background

Hospitals depend on incident reporting to learn from adverse events, but an incident report is only a claim; establishing what actually happened requires a thorough review of the electronic health record (EHR) [1, 2]. The decisive information rarely resides in structured fields. It is embedded in free-text notes written in dense clinical language that differs sharply from the wording of administrative incident reports. For example, an incident report may state "inadequate fall prevention", whereas the corresponding clinical note documents "pt found on floor, s/p fall, head CT neg" (patient found on floor, status post fall, head computed tomography negative). A typical Norwegian hospital record comprises 200 to 300 notes—occasionally extending into the thousands—yet only a handful of these entries are critical to determining the actual sequence of events. Manual chart review is labor-intensive, which severely limits the proportion of incident reports that undergo a rigorous root-cause analysis [1, 2]. Other structured record-review methods—such as the Global Trigger Tool, clinical coding audits, and research chart abstraction—face the same operational bottleneck [3].

Information extraction from unstructured EHR data requires a balance between clinical auditability and scalability. Our earlier Information System for Clinical Concept Searching (ICCS) addressed clinical concept identification with an engineered hybrid framework that combined unsupervised word embeddings, semi-supervised clinical vocabularies, and a precision layer of 35 deterministic rules handling context windows, word dependencies, negation, and section headers [4, 5]. For predefined allergy concepts, this hybrid architecture reached a concept recall of 92.6% and a precision of 88.8% on authentic, unstructured clinical records [5]. In a single-center point-of-care field trial with 81 clinicians in anesthesia and intensive care, the system showed high user acceptance and operational utility [6]. Related work showed that alternative rule-induction paradigms, such as the Tsetlin machine, can learn human-interpretable rules for medical text categorization with competitive accuracy [7].

Three design principles from these hybrid implementations guide the present work [5, 6]. First, assistive systems must present explicit verbatim evidence to the clinician rather than classification labels alone. Second, recall over the complete patient record is safety-critical and takes precedence over the ranking quality of a limited top-k selection; relevance should therefore be decided by an absolute score threshold rather than by an arbitrary cut-off. Third, every intermediate processing step must remain open to clinical inspection to support clinician trust.

Traditional hybrid clinical natural language processing (NLP) pipelines, however, scale poorly. A single clinical concept, such as an active drug allergy, required a vocabulary of approximately 7,000 words and phrases organized in 23 sub-vocabularies, together with hand-crafted rules that required expert design and continuous maintenance [5]. Because locally trained embeddings can memorize patient-specific identifiers, they cannot be shared across institutions, and building the domain-specific knowledge layer requires substantial clinical expert involvement [5]. Most importantly, each adverse event type would require its own knowledge engineering, which makes this approach unfeasible for patient-safety incident review, where questions are open-ended and case-specific.

Prior applications of LLMs to patient-safety data have largely focused on two distinct tasks rather than end-to-end incident verification against the full EHR. First, several studies apply LLMs—including locally hosted open-weight models—to classify or extract structured features from the free-text incident reports themselves, without cross-referencing the underlying patient record [8]. Second, agentic and retrieval-augmented frameworks have been proposed to screen clinical notes for predefined adverse-event triggers [9] or to verify factual claims in generated clinical summaries against the EHR using hybrid retrieval and LLM-as-a-judge architectures [10]. However, cross-checking an open-ended incident narrative against a patient's complete longitudinal record—while enforcing on-premises execution, whole-document relevance filtering across heterogeneous model families, and strictly verbatim evidence attribution—remains largely unexplored.

In our 2023 evaluation, LLMs were considered unsuitable for this kind of clinical integration because of patient-privacy constraints, high computing costs, and limited interpretability [5]. Early implementations also showed insufficient retrieval precision and recall, which led us to conclude that successful clinical search still required intensive manual domain engineering to derive explicit vocabularies and rules [5, 6].

Since then, advances in language models, dense retrieval, and capable open-weight models have substantially changed clinical information processing [11, 12]. Seven technological developments underpin this shift (summarized in Table 1):

- **T1, Reasoning models:** language models trained to generate an explicit chain of reasoning before producing an answer [13–15].
- **T2, Long context:** native context windows of several hundred thousand tokens, allowing whole documents to be processed in a single call, although performance can still degrade when relevant information lies in the middle of long inputs [16, 17].
- **T3, General-purpose dense embeddings:** multilingual text embeddings that capture semantic and cross-lingual relationships without local training [18, 19].
- **T4, Semantic search:** retrieval based on meaning and vector similarity rather than exact string matching [19].
- **T5, Hybrid retrieval and re-ranking:** dense vector retrieval fused with lexical retrieval (BM25) and refined by cross-encoder re-ranking [20–22].
- **T6, Retrieval-augmented generation (RAG):** frameworks in which generated output is grounded in retrieved source text rather than in model parameters alone [23–25].
- **T7, Local deployment:** capable open-weight models and efficient serving frameworks that can run on hospital-owned hardware [26–29].

**Table 1.** Seven technologies, the components of the earlier concept-search system (ICCS) they replace or retain, and their role in the present pipeline.

| | Technology | ICCS (2017–2023) | This pipeline (2026) |
| --- | --- | --- | --- |
| T1 | Reasoning | 35 deterministic rules (context window, dependency, negation, headers) | Reasoning model for the verdict and excerpt judgment; behavioral prompt |
| T2 | Long context | Sentence and paragraph windows | Whole document (and whole candidate set) in one call; 262k tokens |
| T3 | Embeddings | Locally trained unsupervised word vectors (not shareable, fastText-similar method) | General multilingual text embedding, 0.6B parameters |
| T4 | Semantic search | Query expansion of seed words using static word-vector similarity | Dense vector search on generated keywords |
| T5 | Hybrid ranking | Document-level vector coarse-filtering, followed by word-level match and rules | BM25 + vector, rank fusion, union, cross-encoder, threshold |
| T6 | RAG & Evidence | No text generation; keyword/concept highlighting in source text | Strict RAG architecture; generated summary with verbatim sentence attribution |
| T7 | Local open models | Three 48GB Turing GPUs; Local servers; No language model (unsupervised word embeddings only) | Two 96 GB Blackwell GPUs; Qwen3.8-27B and Gemma 4 26B-A4B |

ICCS: Information System for Clinical Concept Searching; RAG: retrieval-augmented generation.

Although LLMs encode substantial clinical knowledge [11, 12], sending patient data to external cloud services raises regulatory and contractual requirements for the processing of health data [30–32], increases the attack surface for data breaches, and creates dependence on vendor-controlled models and interfaces that can change without notice. Regional data-residency offerings mitigate, but do not remove, these concerns [33, 34]. Furthermore, commercial cloud interfaces incur substantial and variable operational costs tied directly to token volume, making large-scale clinical processing financially unpredictable. On-premises open-weight pipelines avoid them by design [35]. The research question therefore shifts from model capability to architectural feasibility: can a locally deployed, instruction-driven pipeline achieve safety-critical document recall with stable reproducibility for incident review; what does this cost in precision and latency; and can a concise behavioral prompt replace extensive vocabulary and rule engineering?

This paper reports preliminary results from EPJ AutoAudit KI (EPJ is the Norwegian acronym for *elektronisk pasientjournal*, the EHR), a pipeline designed to address these questions. We describe:

(1) an architecture in which concise behavioral prompts replace legacy vocabularies and rules and in which all evidence is returned as verbatim text spans, for full auditability and session-level reproducibility;

(2) a preliminary reference-standard framework, reported following STARD 2015, that estimates recall over the entire record using stratified control samples and includes author verification of must-show labels.

(3) an isolation analysis of where along the pipeline performance is lost; and

(4) the trade-offs between recall, precision, runtime, and restart determinism that remain to be engineered.

# Methods

## *Setting and task*

The system is intended for incident review at a Norwegian hospital trust. The user is the incident reviewer. The input is the free-text incident report and the patient identifier, optionally filtered by a time period and specific clinical departments. The system returns three outputs:

(1) the documents the reviewer should see, newest first, with supporting sentences highlighted verbatim;

(2) a short summary in which every claim cites a document; and

(3) a suggested verdict, one of four: *confirmed*, *partly confirmed*, *contradicted* or *not covered*.

The reviewer confirms or rejects each document and makes the final decision; the system is an assistive information-retrieval tool only.

## *Data*

The evaluation used de-identified clinical notes from the MIMIC-III and MIMIC-IV databases, including MIMIC-IV-Note, accessed through PhysioNet under the Credentialed Health Data Use Agreement [36–40]. Public, de-identified data allowed the method to be developed without access to the hospital's own records. Incident reports were written in Norwegian, whereas the clinical notes are in English. Rather than replicating a fully localized production environment, this bilingual setup serves as a deliberate cross-lingual stress test of query generation and retrieval.

All processing, including annotation and translation, took place exclusively on locally operated servers. In accordance with the data use agreement and PhysioNet's guidance on the use of credentialed data with language models and online services [40, 41], no clinical notes or derived data were transmitted to external cloud systems or commercial endpoints.

## *Infrastructure*

All components run on one rack server in a closed network segment, with two 32-core AMD EPYC 9355 processors, 768 GB of memory and two NVIDIA RTX PRO 6000 Blackwell graphics processing units (GPUs) with 96 GB each and no NVLink. Models are served with vLLM [26]:

- **Primary model:** Qwen3.8-27B in bfloat16, a dense hybrid linear/full-attention model with 27B parameters and a native context of 262,144 tokens [17, 42].
- **Second model:** Gemma 4 26B-A4B, a mixture-of-experts model with 25.2B total and 3.8B active parameters, quantized to 4 bits with activation-aware weight quantization (AWQ) [43, 44].
- **Also evaluated:** Qwen3.8-Flash-Next, a mixture-of-experts model with 125B total and 6B active parameters, in NVFP4 format [45]; DeepSeek-V4.1-Flash-1017, a mixture-of-experts model with 552B backbone parameters (8B active per token when reading input and 16B when generating output), quantized to 3 bits [46]; GLM-5.3-Flash, a mixture-of-experts model with 320B total and 18B active parameters, in NVFP4 format [47]; and, as an alternative second model, MedGemma 27B, a dense model with 27B parameters, quantized to 8 bits (FP8) at load time, which also generated the reference standard (see Preliminary reference standard).
- **Retrieval models:** Qwen3-Embedding-0.6B as the bi-encoder, Qwen3-Reranker-0.6B as the ranking cross-encoder [18], and jina-reranker-v2-base-multilingual as a thresholded cross-encoder [48].

The index holds 13.2 million text chunks in a Chroma vector database. To maximize reproducibility, all generation used greedy decoding with a fixed seed and, except for GLM-5.3-Flash, with prefix caching disabled. Measurement runs held an exclusive GPU lock, because floating-point reductions are non-associative and the output of batched inference can therefore depend on batch composition [49–51].

### *Pipeline*

The pipeline is shown in Figure 1.

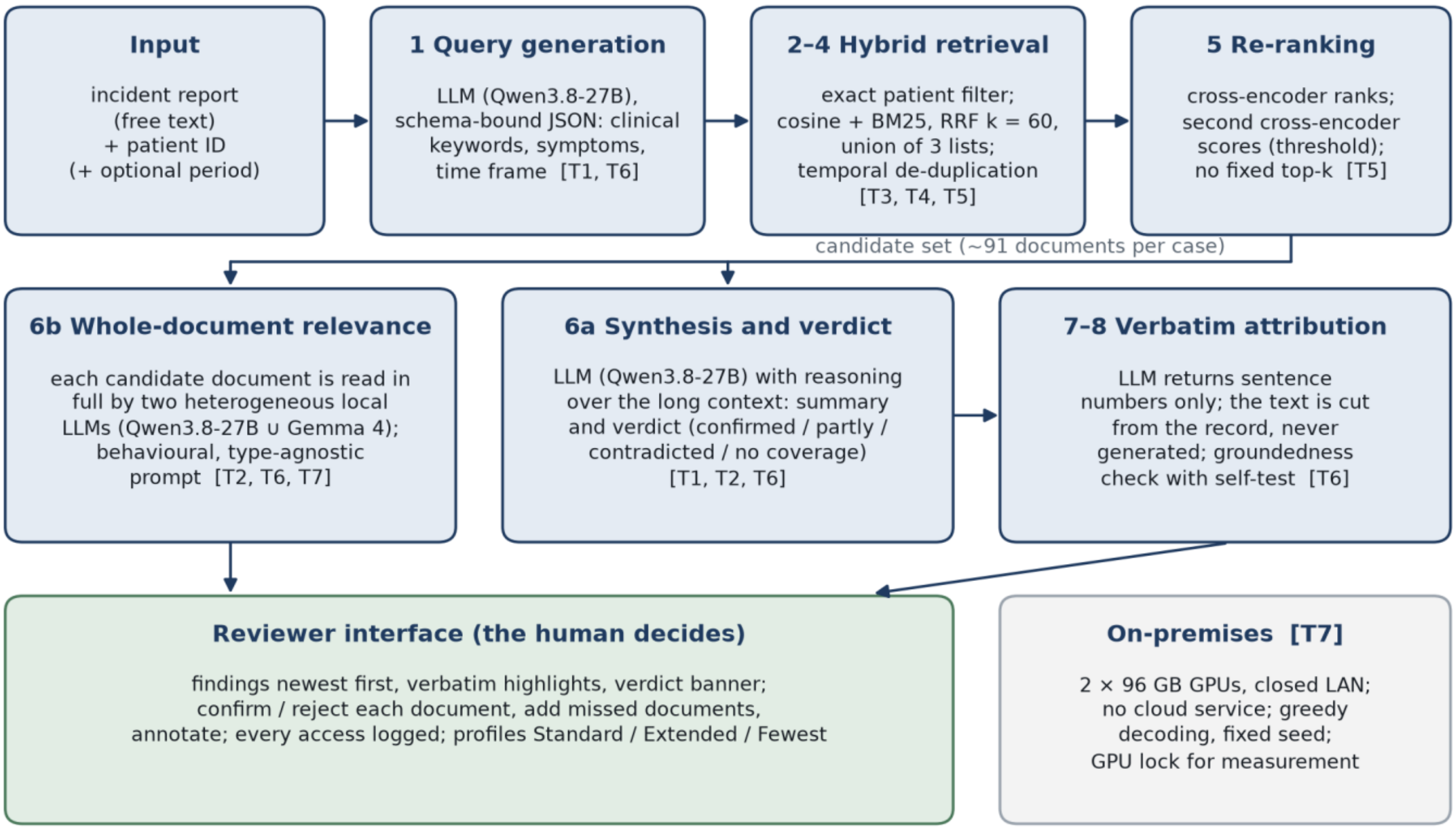

**Figure 1.** Architecture of the pipeline. The labels T1–T7 refer to the seven technologies in Table 1. Every piece of text shown to the reviewer as evidence is extracted from the EHR by sentence number.

**Query generation.** The primary model reads the incident report and returns, under a server-enforced JSON schema, up to 16 clinical keywords and up to 10 symptoms and conditions, together with a target time frame. The model is told the language of the clinical notes, so that the terms are written in that language. The schema and the limits on the number of terms were introduced after pilot runs in which unconstrained generation from vague incident reports produced hundreds of redundant search terms. This boundary, thus, prevents keyword dilution in the downstream hybrid ranking stage (T5) and stabilizes retrieval latency by forcing the model to prioritize the most critical clinical markers.

**Hybrid retrieval.** All chunks for the patient are fetched by identifier and ranked locally by cosine similarity [18, 19] and by BM25 ($k_1 = 1.5$, $b = 0.75$) [20]. The two rankings are fused by reciprocal rank fusion ($k = 60$) [21]. To preserve recall in dense histories, the candidate pool is the union of the top 160 fused chunks and the top 40 from each method, so that chunks ranked highly by only one method survive. Near-duplicates (cosine similarity $> 0.97$) are clustered, and the earliest, latest and highest-scoring chunk of each cluster are kept. For patients with very long histories (e.g., more than 1,000 documents), this fixed candidate depth is a potential retrieval bottleneck; its possible effect is covered by the conservative recall bound described below.

**Re-ranking with a threshold.** A cross-encoder orders the candidates [18, 22], and a second cross-encoder scores each against an absolute threshold of 0.04 [48]. In line with our earlier finding that clinical relevance is better captured by an absolute threshold than by a fixed top-k cut-off [5], the context budget of 240 chunks was set high enough not to bind in normal operation. Hyperparameters, including the threshold and the budget, were chosen by leave-one-case-out cross-validation on pilot data. Two caps apply: at most four chunks per note and at most half of the budget per note type.

**Synthesis and verdict.** The primary model, with reasoning enabled (effort "medium", budget 60,000 tokens), reads the candidate chunks in chronological order [13–15]. It writes a Norwegian summary with numbered citations, a verdict with a rationale and a list of relevant chunks [23–25]. Through iterative prompt refinement, the final prompt was designed to instruct the model to reason about time, to look for contradicting evidence, to accept that the record may not document the event, and to treat equivalent documents alike. During development, several alternative pipeline configurations were explored; for instance, a map-reduce variant was tested, in which batches of 8–12 chunks were screened in separate calls and only the retained chunks entered a single synthesis call; on three pilot cases it found 21 instead of 29 relevant documents and was not adopted.

**Whole-document relevance.** This step decides which documents are shown. Every candidate document is read in full, independently, by the primary model and by the secondary model [42, 43]. Each model answers *yes*, *no,* or *uncertain*, with a short rationale. The prompt describes the desired behavior rather than specific document types, so that the judgment does not depend on note-type labels:

- show primary evidence of the event or of a decisive change in status;
- for reports that an action was omitted, treat the documented need, the risk, and the severity as evidence;
- hide routine entries, cyclical repetitions, and passing mentions.

In the standard profile, a document is shown if either model answers *yes*. An answer that cannot be parsed defaults to showing the document and raises a system flag, so that no failure is silent.

**Verbatim attribution and groundedness.** Following LongCite [52], each shown document is split into numbered sentences. The model returns only sentence numbers, and the software cuts those sentences from the stored text, so the evidence shown to the reviewer is always literal text from the record. A separate check tests each summary claim against its cited sources; the check is marked unreliable unless a built-in self-test scores 1.0.

**Profiles and interface.** Four profiles are offered: *Standard*, *Extended*, *Fewest,* and *Prototype*. In the interface, reviewers confirm or reject each document, add documents the system missed, edit highlights and may override the suggested verdict. An override requires a written justification, and the model's verdict is kept in an append-only log, in line with the human-oversight requirements of the EU Artificial Intelligence Act [53]. The help text warns explicitly against automation bias [54, 55].

### *Preliminary reference standard*

Cases were derived from published phenotype annotations of MIMIC-III clinical notes [56, 57]. For each phenotype, a synthetic incident report was written describing an event that the patient's record might or might not support. Twenty-one cases (phenotype × patient) were selected, comprising 3,411 notes (median 151 per patient; maximum 408).

For this preliminary study, a reference standard was generated with MedGemma 27B, an open-weight medical language model [58], executed locally under an annotation protocol designed by the authors. The reference model labeled the raw clinical text and assigned case-level verdicts while remaining blinded to the pipeline's relevance judgments. All case-level verdicts were subsequently adjudicated by the two authors (a physician and a specially trained registered nurse), while a stratified sample of the document-level annotations was reviewed to validate label quality. The study is reported following STARD 2015 [59] and, where applicable, the TRIPOD-LLM reporting guideline [60].

The annotation protocol produced labels at four levels:

- **Level 1, document relevance:** 232 documents were labeled; 214 were judged relevant to the incident (level 1a), of which 138 were judged *must-show*, that is, documents the reviewer must see to assess the incident (level 1b).
- **Level 2, evidence sentences:** the reference model marked 187 evidence sentences in 85 documents.
- **Level 3, summary groundedness:** assessed by the automated verification check integrated in the pipeline.
- **Level 4, case and system verdicts:** the reference model assigned a preliminary verdict to each case (13 partly confirmed, 4 confirmed, 4 contradicted) and rated 60 system verdicts for clinical defensibility.

Because case-level verdicts serve as the primary evaluation endpoint, the model's preliminary case verdicts were superseded by independent human adjudication. Each author independently judged whether the incident had *occurred*, *partly occurred*, or *not occurred*, with access to the reference model's verdict, rationale, and automatically retrieved source sentences. On the binary scale used for all comparisons, *partly occurred* counted as *occurred* (matching the system's scale). Disagreements crossing this binary boundary were resolved by consensus, whereas cases where the authors differed only between *occurred* and *partly occurred* were recorded with both answers as acceptable (yielding 16 *occurred* and 5 *not occurred*).

To assess the validity of the model-generated document labels, both authors reviewed a case-stratified random sample of 69 of the 138 *must-show* documents (Level 1b) against the corresponding incident report. Each author first judged the documents independently—blinded to the pipeline's output but with the reference model's rationale visible—classifying each as *must-show*, *relevant but not must-show*, or *not relevant*. Individual judgments were locked prior to consensus resolution so that pre-consensus inter-rater agreement could be reported unchanged. Evidence sentences (Level 2) were not systematically reviewed. Because this sample included only documents labeled *must-show* by the reference model, the reviewers were aware of this baseline label; consequently, this check estimates the precision of the reference labels rather than recall (i.e., missed *must-show* documents). Furthermore, because both authors developed the system, this verification is not independent of the development team.

To control for upward bias in recall from unlabeled documents, two random control samples were drawn and labeled under the same blinded conditions. Control sample 1 comprised 40 unshown candidate documents (of 1,065) and 20 never-retrieved notes (of 1,496). Control sample 2 comprised 60 unshown candidate documents stratified by model judgment: 20 of the 125 documents the system judged relevant and 40 of the 925 it judged not relevant.

### *Estimating recall over the entire record*

We partitioned all 3,411 notes into four cells:

- **Labeled** (272 notes; 232 from the initial protocol and 40 from control sample 1): labels are known.

- **Shown but unlabeled** (593 notes): the must-show rate was estimated for statistical evaluation by note type and model judgment from a labeled batch.
- **Candidates neither shown nor labeled** (1,050 notes): estimated by stratified Horvitz–Thompson estimation [61] from control sample 2.
- **Never retrieved** (1,496 notes): estimated from control sample 1, in which 0 of 20 notes were must-show.

Recall is the estimated number of must-show documents in the shown set divided by the estimated total number of must-show documents. Precision is the estimated proportion of must-show documents among those shown. Confidence intervals (CIs) are percentile bootstrap intervals [62]. As a conservative bound, we also report recall when the must-show rate among never-retrieved notes is set to the upper limit of the two-sided 95% Clopper–Pearson interval for 0 of 20 (16.8%) [63]. All reported numbers were computed by code from stored run logs.

### *Error analysis and sensitivity testing of candidate retrieval*

To examine whether the fixed candidate depth could be replaced by a score threshold, and why relevant documents would then be lost, we performed a pre-specified error analysis of candidate retrieval. Query terms were taken from a stored run of the standard configuration and held fixed, and the baseline configuration was reproduced exactly before any variant was computed. Five threshold families were applied at the note level, using the best-scoring chunk of each note: (1) an absolute cosine-similarity threshold; (2) a threshold relative to the best-scoring note of each case; (3) the top $p\%$ of notes per case; (4) an absolute score threshold on the second cross-encoder; and (5) a per-case knee point, defined as the point of maximum distance from the chord of the sorted similarity curve. Candidate depth itself was also varied from 40 to 320 chunks. Primary endpoints were *must-show* recall and the proportion of the record retained; for each threshold family, we report the most restrictive level achieving at least 95% *must-show* recall. Separation of *must-show* documents from remaining notes in each record was summarized using the area under the receiver operating characteristic curve (AUC).

To identify why documents were lost, the primary model (run locally without reasoning) classified all 214 relevant documents by relevance type—explicit, indirect, or arising from missing documentation—and extracted up to six key concepts verbatim from each document. For each concept, the model indicated whether the query covered it with the exact word, a synonym or morphological variant, a related term, or not at all, while lexical matches between query terms and documents were determined by deterministic rules. Each relevant document was assigned all applicable labels across five categories: (1) a query term matched a central concept lexically (indicating a ranking rather than vocabulary failure); (2) relevance was indirect or arose from missing documentation; (3) a central concept was absent from the query; (4) a central concept was covered only by a query term in another language; and (5) a central concept was covered only by a synonym or related term without a lexical match. Label frequencies among lost versus retained relevant documents were compared using Fisher's exact test. These classifications were verified automatically rather than manually: extracted key concepts were required to appear verbatim in the source document, and lexical matches were rule-based. Full results per case and level are provided in Additional file 3.

Next, we evaluated five pre-specified modifications to candidate retrieval against the baseline configuration across all cases without altering the deployed system:

- **Clinical query expansion:** Adding up to ten query terms phrased in the register of clinical documentation (findings, test results, procedures, equipment, medications, and common abbreviations), generated by the primary model from the incident report and existing query terms without access to the patient record.

- **Record-constrained queries:** Restricting vector and cross-encoder queries solely to query terms present in the patient's record.
- **Combined expansion and constraint:** Combining clinical query expansion with record-constrained queries.
- **Pseudo-relevance feedback:** Extracting ten terms from the ten chunks with the highest BM25 scores in the patient's record, weighted by within-record TF-IDF and added as a separate component of the candidate union so that the fused baseline ranking remained unchanged.
- **Full-report cross-encoding:** Using the complete incident report instead of extracted query terms as input to the cross-encoder.

For these modifications, the safety endpoint was the loss of any *must-show* document at the baseline candidate depth, while efficiency was assessed via *must-show* recall at smaller candidate depths and under the top-$p\%$ rule.

Finally, to evaluate retrieval performance in very long records, we inserted synthetic clinical notes into 30 large MIMIC-III records ($\geq 500$ notes; median 1,367 chunks) and 9 medium-sized records (median 346 chunks). For each record, GLM-5.3-Flash [47], run locally, generated a plausible patient-safety event within a real hospital admission and authored 7 to 15 notes documenting the event—explicitly or indirectly—in the style of the admission's native notes, alongside three unrelated control notes. This synthetic benchmark procedure was fully automated without manual review.

### *Objective and statistics*

The objective was specified in advance: a must-show recall of at least 90% acts as a gate, and precision is maximized subject to that gate. We did not use the F-measure, because it allows recall to be traded for precision at a rate that is unacceptable in safety review. Instead, we report work saved over sampling (WSS) [64]. Paired comparisons used McNemar's test [65], verdict agreement Cohen's $\kappa$ [66], and run-to-run stability Gwet's AC1 [67]; hyperparameters were chosen by leave-one-case-out cross-validation. Agreement between the two authors was summarized by percentage agreement, Cohen’s $\kappa$ and Gwet’s AC1, which is less affected than $\kappa$ by the high prevalence expected in a sample of positive labels; agreement with the reference model is reported as the proportion of sampled must-show labels confirmed by consensus, with Wilson and case-level bootstrap confidence intervals. Case verdicts were compared on a pre-specified binary scale: the incident occurred, fully or partly, or it did not. Agreement between the authors' verdicts before consensus is reported on this scale and on the three-level scale, for which a linearly weighted $\kappa$ gives partial credit to adjacent categories. The system's verdicts "confirmed" and "partly confirmed" were counted as occurred, "contradicted" and "not covered" as not occurred, and a missing verdict as a disagreement. Given the small sample of this preliminary study, statistical tests are reported descriptively and were not corrected for multiple comparisons.

## Results

### *Saturation of initial candidate retrieval*

The candidate set held a mean of 91.2 documents per case. It contained every known must-show document and 94.6% (95% CI 78.6–99.0%) of the relevant (level 1a) documents. On the larger phenotype set from which the cases were drawn (125 cases, 103 patients, 15,980 notes) [56, 57], it contained 96.7–97.1% of the documents annotated for the phenotype. None of the 20 randomly sampled never-retrieved notes was must-show.

Lexical and semantic search were complementary. On 573 annotated notes from the SNOMED CT Entity Linking Challenge [68], only 78.2% contained the query concept in any inflected form, whereas fused retrieval reached 91.1%. The cross-encoder raised recall at 20 by 46.8 percentage points over rank fusion alone. Replacing a fixed top-k with a threshold-based context raised recall on an early test set from 0.390 to 0.492 without adding false positives. In contrast, expanding queries with the Unified Medical Language System (UMLS) [69]; Medical Subject Headings (MeSH) [70] and MedDRA (including Norwegian editions of both); Norwegian clinical terminologies (including ICD-10, ICPC-2, the procedure classifications NCMP/NCSP/NCRP, national laboratory and pathology code systems, SNOMED CT, and the FEST medicines register with ATC codes); locally trained fastText embeddings [71]; or hyperbolic SNOMED CT encoders [72] changed end-to-end recall by between 0 and −0.12.

### *Distinguishing general relevance from must-show evidence*

Of the 214 relevant documents, 138 (64.5%) were must-show (Figure 2). The proportion varied by note type: 99 of 112 discharge summaries (88.4%) compared with 39 of 102 other notes (38.2%). The other notes included 19 of 35 nursing notes, 5 of 20 radiology reports and 2 of 14 electrocardiogram reports. All recall figures below therefore refer to level 1b.

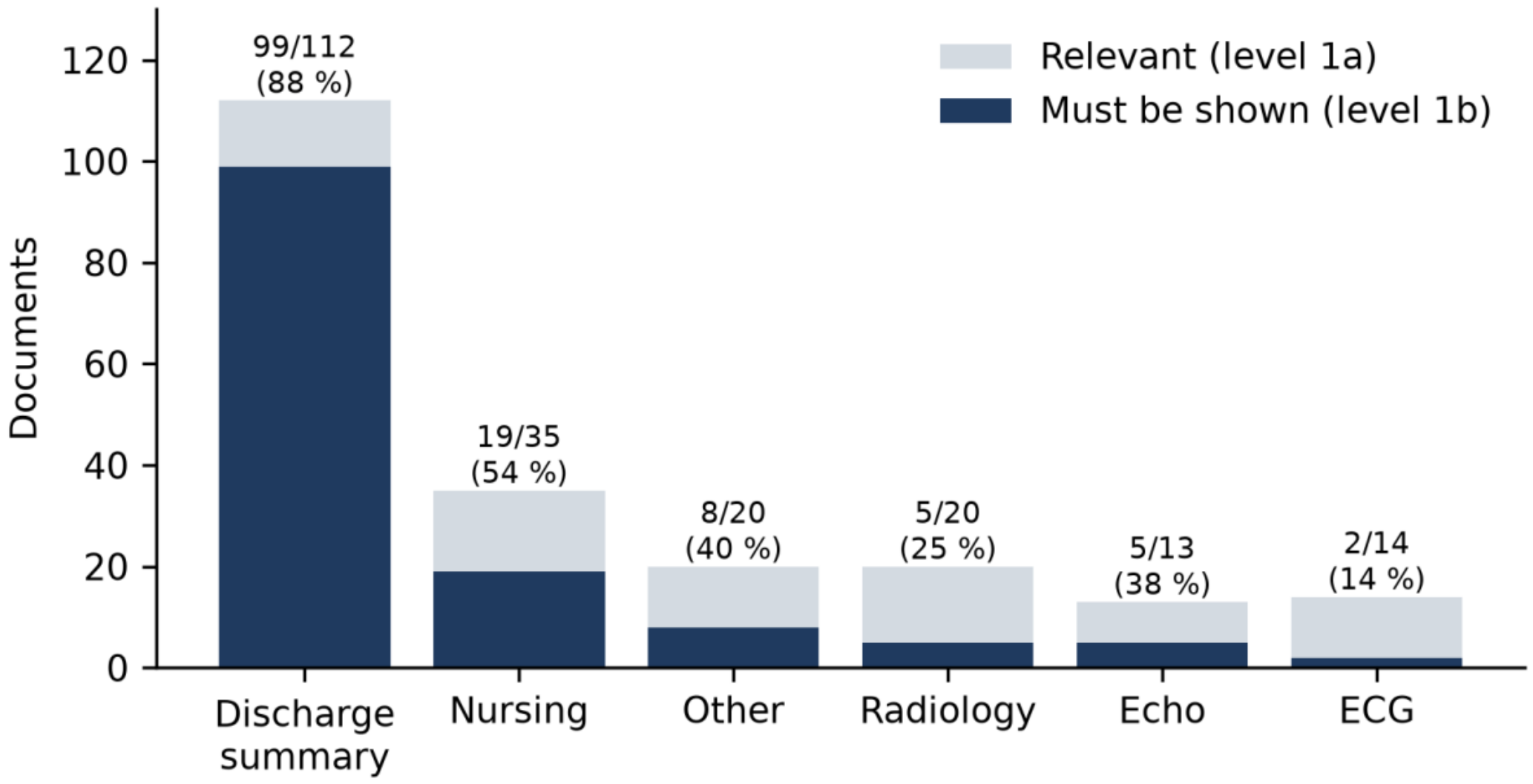

**Figure 2.** Relevant (level 1a) and must-show (level 1b) documents by note type among the 214 documents judged relevant in the reference standard. The numbers are must-show / relevant.

The authors confirmed 65 of the 69 sampled must-show labels (94.2%; 95% CI 86.0–97.7% by the Wilson method and 88.8–100% by case-level bootstrap) by consensus; of the other four, three were judged relevant but not must-show and one not relevant. Before consensus, the two authors confirmed 66 and 63 labels, respectively, and agreed on 64 of 69 (92.8%; $\kappa = 0.41$; AC1 = 0.92); the low $\kappa$ despite high agreement reflects the high prevalence of must-show labels in the sample (positive agreement 96.1%, negative agreement 44.4%). When the four rejected documents were treated as not must-show, the estimated recall of the standard configuration changed from 97.2% to 97.3%, because all four were among the documents shown, and precision from 44.6% to 42.2%.

### *Document relevance judgment as the primary bottleneck*

Table 2 and Figure 3 compare 31 configurations using the same estimator. All configurations were run within a single server session to avoid non-determinism across restarts. The frozen prototype, which judged candidate chunks as a list, showed 8.0 documents per case, with an estimated recall of 20.6% (95% CI 17.3–25.0%) and a precision of 63.0%. Retrieval had placed all known must-show documents in front of the model, so virtually all losses occurred at the relevance-judgment stage.

**Table 2.** Selected configurations: estimated recall of must-show documents over the entire record (95% bootstrap CI), conservative recall, precision, documents shown per case and time per case.

| # | Configuration [profile] | Recall, % (95% CI) | Conservative recall, % | Precision, % (95% CI) | Documents per case | WSS, % | Minutes per case |
|---|---|---|---|---|---|---|---|
| 1 | Prototype: Qwen3.8-27B judges the whole list of excerpts in several jobs, no threshold [Prototype] | 20.6 (17.3–25.0) | 13.8 | 63.0 (55.4–72.6) | 8.0 | 15.7 | 4.2 |
| 3 | Qwen3.8-27B per excerpt ('event'), all shown | 79.7 (67.9–90.3) | 53.4 | 50.0 (40.8–58.5) | 38.9 | 55.7 | 6.4 |
| 4 | Qwen3.8-27B per excerpt ('event') + whole-document filter + discharge summaries | 73.6 (61.5–83.3) | 49.2 | 54.5 (45.5–63.4) | 32.7 | 53.5 | 7.8 |
| 6 | Qwen3.8-27B whole document + discharge summaries | 83.9 (71.0–93.3) | 56.0 | 51.3 (42.8–59.0) | 39.4 | 59.7 | 8.0 |
| 14 | Qwen3.8-27B whole document with reasoning + discharge summaries | 78.9 (69.1–87.4) | 53.0 | 52.2 (42.1–62.9) | 37.0 | 56.2 | 20.0 |
| **8** | **Qwen3.8-27B whole document + discharge summaries ∪ Gemma 4 whole document [Standard]** | **97.2 (96.7–99.1)** | **65.7** | **44.6 (36.7–53.6)** | **54.6** | **63.6** | **8.4** |
| 9 | Qwen3.8-27B whole document + discharge summaries ∪ MedGemma whole document | 96.2 (95.5–97.0) | 64.8 | 38.1 (31.1–45.9) | 62.4 | 57.8 | 10.3 |
| 7 | Qwen3.8-27B whole document ∪ per excerpt 'event' ∪ 'risk' [Extended] | 100.0 (100.0–100.0) | 67.0 | 30.9 (25.2–37.3) | 78.7 | 51.5 | 10.7 |
| 10 | Qwen3.8-Flash-Next whole document + discharge summaries [Fewest] | 78.8 (68.9–88.0) | 52.9 | 71.5 (59.9–84.4) | 27.0 | 62.2 | 6.4 |
| 21 | DeepSeek-V4.1-Flash whole document + discharge summaries | 95.6 (92.3–99.2) | 64.5 | 51.5 (42.4–61.7) | 46.1 | 67.2 | 7.8 |
| 26 | DeepSeek-V4.1-Flash whole document + discharge summaries, verdict from Qwen3.8-27B† | 95.6 (92.3–99.2) | 64.5 | 51.5 (42.4–61.7) | 46.1 | 67.2 | 8.5 |
| 29 | GLM-5.3-Flash whole document + discharge summaries ∪ Gemma 4 whole document | 95.2 (92.5–97.7) | 64.3 | 43.6 (35.8–52.5) | 54.6 | 61.6 | 11.5 |

Row numbers refer to the full table of 31 configurations (Additional file 1). For rows 6–20, the verdict was re-run on a fixed document set: agreement with the authors' consensus verdict on the binary scale was 18/21 ($\kappa$ 0.50) for the primary model and 17/21 ($\kappa$ 0.48) for Qwen3.8-Flash-Next at a reasoning budget of 20,000 tokens, and 17/21 ($\kappa$ 0.39) for the primary model at 60,000; always answering that the incident occurred would give 16/21. With DeepSeek-V4.1-Flash or GLM-5.3-Flash in the primary role (rows 21–31), agreement at 20,000 tokens was 14/21 and 14/21 ($\kappa$ 0.19 and 0.14; two missing DeepSeek-V4.1-Flash verdicts counted as disagreements); row 26 uses the verdict of Qwen3.8-27B. † Post hoc combination; on the on-premises server, the two models cannot be held in GPU memory at the same time, so this configuration would require swapping models between pipeline steps. ∪: union of the documents shown by each component; CI: confidence interval; WSS: work saved over sampling at the observed recall.

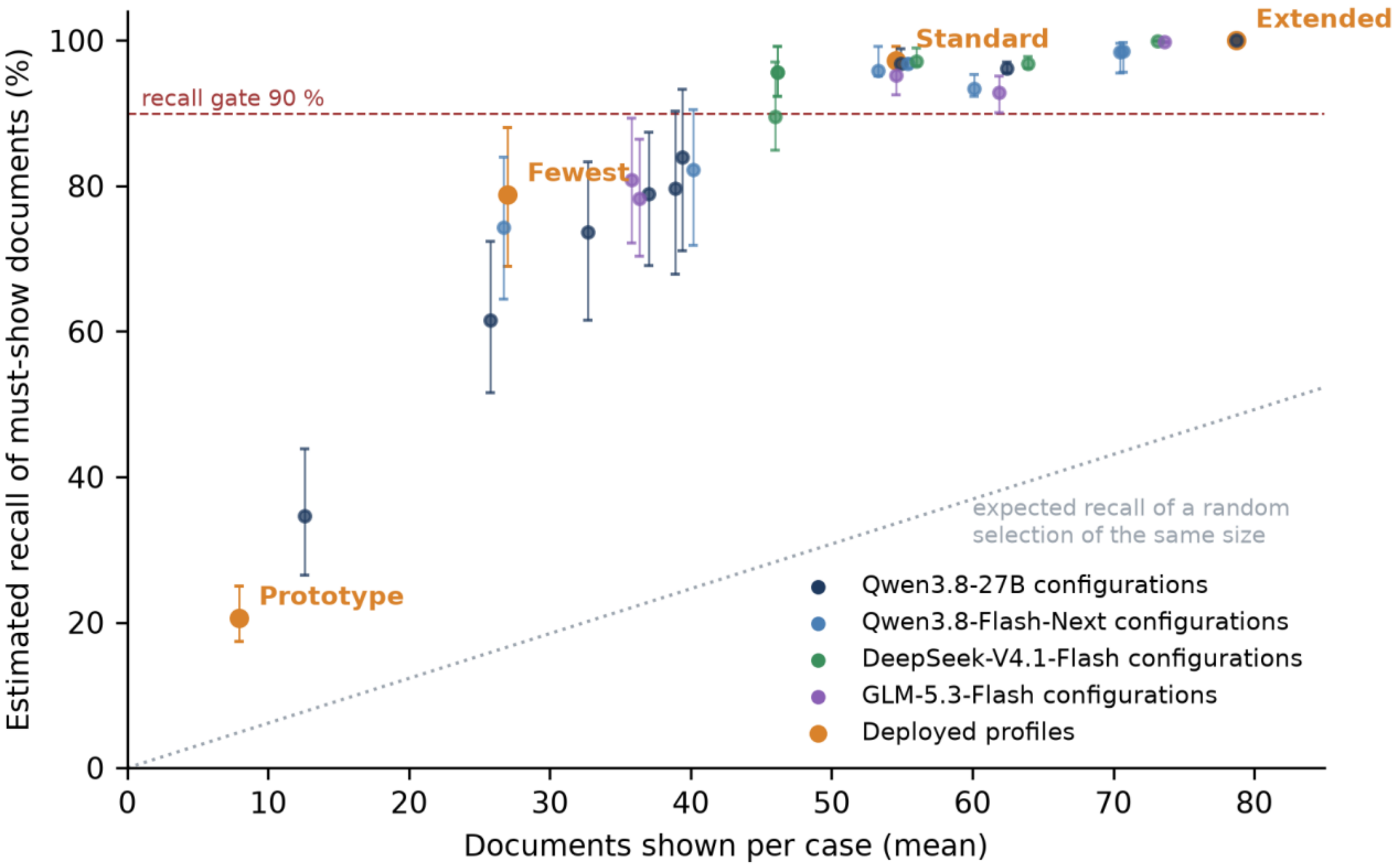

**Figure 3.** Estimated recall of must-show documents against the number of documents shown per case for 31 configurations, with 95% bootstrap confidence intervals. The dotted line is the expected recall of a random selection of the same size. The dashed line is the pre-specified 90% recall gate.

Three design choices changed this:

(1) **Whole documents.** When the primary model read each candidate document in full rather than judging excerpts followed by a whole-document filter, recall rose from 73.6% to 83.9%, with 39.4 instead of 32.7 documents shown per case (Table 2, rows 4 and 6).

(2) **A second, differently trained model.** Taking the union with an independent whole-document judgment by Gemma 4 raised recall to 97.2% (95% CI 96.7–99.1%), with 54.6 documents per case and a precision of 44.6% (95% CI 36.7–53.6%); this is the standard profile. The gain depended on the second model being different: variation within one model (different roles or several question dimensions) added nothing. MedGemma as the second model gave a similar recall but showed more documents. With DeepSeek-V4.1-Flash in place of the primary model, a single model came close to this recall: 95.6% without a second model, at a precision of 51.5% and 46.1 documents per case (Table 2, row 21); GLM-5.3-Flash alone reached 80.8% (Additional file 1, row 27). Adding Gemma 4 to either model did not improve on the standard profile (Additional file 1, rows 23 and 29: recall 97.1% and 95.2%, precision 43.4% and 43.6%).

(3) **Behavioral rules instead of type rules.** In a separate comparison on the 214 relevant documents, we tested a prompt with rules keyed to note types ("nursing: hide routine; radiology: hide chronic findings"). It reached a must-show recall of 46.4%, compared with 86.2% for the same prompt without type names. The loss came entirely from discharge summaries (36.4% vs 92.9%), a note type for which no rule had been written. Rules written for some note types thus degraded performance on others, whereas abstract behavioral instructions were robust.

Reasoning helped for some tasks and not for others. For whole-document judgment, enabling reasoning lowered the primary model's recall from 83.9% to 78.9% and raised the time per case from 8.0 to 20.0 minutes. For single-excerpt judgment, it raised recall on 332 labeled candidates from 87.7% to 96.1% (McNemar $p = 0.002$) [65]. For DeepSeek-V4.1-Flash and GLM-5.3-Flash, enabling reasoning likewise did not improve whole-document judgments on the same 332 labeled candidates.

The other profiles span the trade-off. *Extended* showed all known must-show documents, at 78.7 documents per case (precision 30.9%). *Fewest* showed 27.0 documents per case, with a recall of 78.8% and a precision of 71.5%. All profiles performed well above the expected recall of a random selection of the same size (Figure 3). The standard profile achieved a WSS of 63.6%. The conservative recall bound was 65.7% for the standard profile and 67.0% for the extended profile (Table 2).

### *Case verdict*

Before consensus, the two authors agreed on 19 of 21 case verdicts on the binary scale ($\kappa = 0.74$) but on only 13 of 21 on the three-level scale ($\kappa = 0.41$; linearly weighted $\kappa = 0.44$); six of the eight differences lay between occurred and partly occurred. With a reasoning budget of 60,000 tokens, the suggested case verdict agreed with the authors' consensus verdict in 17 of 21 cases on the pre-specified binary scale ($\kappa = 0.39$; 95% bootstrap CI $-0.13$ to 0.83) [62, 66]. Always answering that the incident occurred, the majority class, would yield 16 of 21 correct verdicts. The system was correct where this baseline was wrong in 2 cases, and the reverse held in 1 (exact McNemar test, two-sided $p = 1.0$) [65]. At a reasoning budget of 20,000 tokens, the primary model agreed in 18 of 21 cases; with other models in the primary role, agreement was 17 of 21 for Qwen3.8-Flash-Next and 14 of 21 for both DeepSeek-V4.1-Flash and GLM-5.3-Flash (exact McNemar tests against Qwen3.8-27B, two-sided $p = 1.0$, 0.125 and 0.125) [65]. The reference model's verdicts agreed with the authors' adjudicated verdicts in 20 of 21 cases on the binary scale; however, the authors were not blinded to the model's outputs during adjudication. When the reference model rated whether the system's verdicts were defensible given the evidence shown, 58 of 60 ratings (96.7%) were affirmative.

### *Verbatim evidence and secondary evaluation metrics*

In an early measurement against the 187 reference evidence sentences, the system's highlights covered 62.0% of the reference sentences (highlight precision 21.0%). On the external MDACE benchmark [73], the system found at least one correct evidence span for 94.1% of codes. By construction, no generated text is presented as evidence.

Two negative-control reports were tested, and neither was confirmed: transfusion of the wrong blood type was rated "contradicted", and surfactant overdose in a newborn was rated "not covered". Within one server session, all 30 of 30 logged document judgments were reproduced exactly. Across server restarts with identical weights, prompts, seed and settings, verdicts agreed in about 99% of cases and raw text in about 70% [49–51, 74]. The standard profile took a mean of 8.4 minutes per case.

On LiveBench (Figure 4) [27], the primary model scored 75.3, compared with 76.2 for Qwen3.8-Flash-Next, 81.1 for DeepSeek-V4.1-Flash, 71.6 for GLM-5.3-Flash, and 83.4 for the best closed model. Over five years of continuous operation, renting an equivalent virtual machine in the EU regions of the two largest cloud providers would cost between NOK 1.9 and 6.6 million, depending on commitment terms, whereas the local server cost approximately NOK 1.25 million over the same period, including power and cooling (Table 3) [75–77].

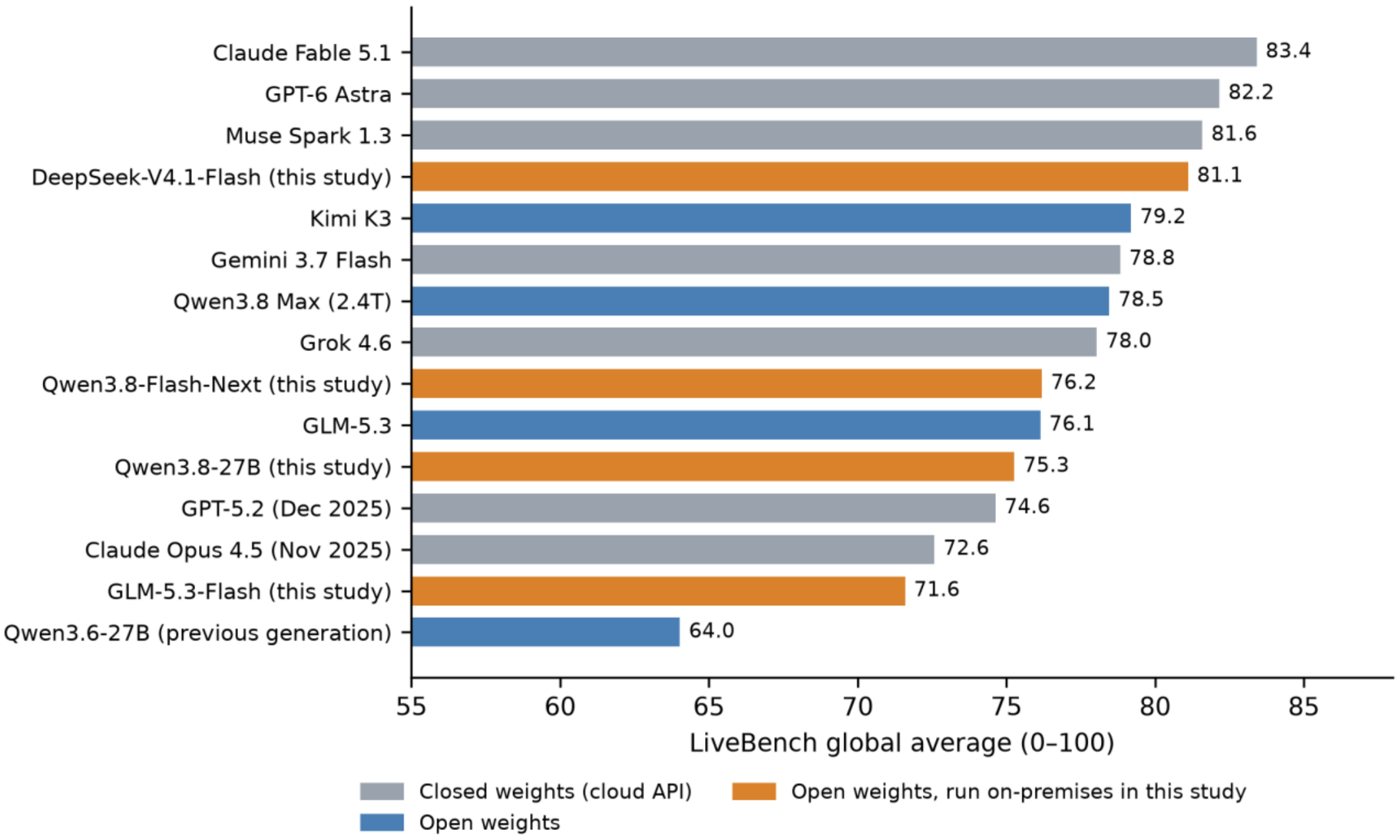

**Figure 4.** LiveBench global average (the unweighted mean of seven category means) for selected closed-weight and open-weight models, recomputed from the per-task scores published by LiveBench (retrieved 26 September 2026) [27]. The orange bars are the models run on premises in this study. Scores refer to the publicly benchmarked releases. Apart from Qwen3.8-27B, the models were run here in quantized form (see Methods), and DeepSeek-V4.1-Flash in its 17 October update, which postdates the benchmarked release.

**Table 3.** Five-year cost of running a virtual machine with two RTX PRO 6000 GPUs around the clock in EU regions of the two largest cloud providers, compared with the local server.

| Option | USD per hour (2 GPUs) | NOK million, 5 years | Relative to local server |
| --- | --- | --- | --- |
| Local server (purchase, power and cooling) | – | 1.25 | 1.0 |
| AWS, 3-year commitment | 4.49–5.83 | 1.9–2.4 | 1.5–1.9 |
| Azure, 3-year commitment | 6.29–6.93 | 2.6–2.9 | 2.1–2.3 |
| AWS, 1-year commitment | 7.03–9.11 | 2.9–3.8 | 2.3–3.0 |
| Azure, 1-year commitment | 9.15–10.07 | 3.8–4.2 | 3.0–3.4 |
| AWS, no commitment (pay-as-you-go) | 11.95–15.50 | 5.0–6.5 | 4.0–5.2 |
| Azure, no commitment (pay-as-you-go) | 14.30–15.74 | 6.0–6.6 | 4.8–5.2 |

List prices retrieved 27 September 2026 [75, 76], converted at NOK 9.51 per USD [77]. Virtual machine only; storage, backup, networking, support agreements and value-added tax are excluded. Ranges span the regions (AWS: Stockholm, Frankfurt; Azure: Sweden Central, Germany West Central, West Europe, North Europe) and, for AWS, shared or dedicated hardware.

### *Error analysis and sensitivity testing of candidate retrieval*

With the query terms held fixed, the current configuration retained 56.1% of the 3,411 notes (all notes in 6 of the 21 cases) and all 138 must-show documents (Figure 5). No threshold family matched it. The most restrictive levels with a must-show recall of at least 95% retained 50.1% of the notes (top 50% per case; recall 97.1%), 51.6% (relative cosine, $\delta = 0.175$; 95.7%), 52.3% (cross-encoder score of at least 0.0425; 96.4%) and 59.0% (absolute cosine of at least 0.288; 97.1%). At approximately the same volume as the current configuration, an absolute cosine threshold lost 8 must-show documents. The per-case knee point retained 44.4% of the notes at a recall of 76.1%. Reducing the candidate depth to 120 chunks retained 44.8% of the notes and lost 7 must-show documents; increasing it to 320 chunks lost 1, because the cap of half the context budget per note type then displaced a nursing note.

Within cases, must-show documents were well but not completely separated from the other notes (median AUC 0.88 for cosine similarity, 0.85 for the cross-encoder score and 0.92 for the number of matching query terms; lowest 0.63). The median cosine similarity of must-show documents ranged from 0.33 to 0.55 between cases, so no single absolute threshold suited all cases. Of the 516 generated query terms, 250 (48%) did not occur anywhere in the patient's record, and the proportion of such terms was negatively correlated with the similarity level of the case (Spearman $\rho = -0.48$; $p = 0.03$). In a replay on the 125-case phenotype set [56, 57], the current candidate depth retained every phenotype-annotated note in the 118 records with fewer than 800 chunks but only 12 of 18 in the 7 records with 800 to 1,066 chunks; a larger depth recovered them only when the cross-encoder budget was enlarged with it. With synthetic events inserted into large records, the current depth retained 164 of 165 notes that described the event explicitly but only 117 of 158 that documented it indirectly. With an enlarged cross-encoder budget, a depth of 640 chunks or of half the record raised this to 125 and 122 of 158, respectively, at about three times the number of candidates, whereas in medium-sized records a depth of 320 chunks raised it from 33 to 43 of 47.

Of the 214 relevant documents, the primary model classified 106 as explicitly relevant, 72 as indirectly relevant and 36 as relevant because documentation was missing; 97.6% of its 961 key concepts occurred verbatim in the documents. Rank-based cuts lost short technical reports first. At the top-50% level, 11 of the 16 relevant documents lost were electrocardiogram reports (of 14 relevant electrocardiograms in all), their median length was one chunk (four among retained documents), 15 were relevant only indirectly or through missing documentation (94% vs 47% of retained relevant documents; $p < 0.001$), and in 11 a central concept was absent from the query (69% vs 30%; $p = 0.004$). In the two heart-failure cases, for example, the electrocardiograms documented conduction abnormalities and old infarctions, whereas the queries named heart failure through abbreviations such as "HF", "HFrEF" and "EF", which did not occur in either record. Absolute thresholds instead lost explicitly relevant documents in cases with low similarity levels, often documents in which a central concept was covered only by a synonym or related term (at a cosine threshold of 0.30, all 13 lost documents compared with 74% of retained ones; $p = 0.04$). In one case, a discharge summary and a radiology report described "ethyl alcohol abuse" and "EtOH cirrhosis", whereas the query used "alcohol use disorder" and "AUD". At the cross-encoder threshold, 8 of the 9 lost relevant documents were discharge summaries or radiology reports, as with the absolute cosine threshold, whereas the per-case knee point lost documents of every cause in proportion to their frequency among relevant documents. Language was not a factor, because query generation was told the language of the notes: of the 516 query terms, 477 were English, 37 Latin or shared clinical terms and 2 Norwegian. Additional file 3 gives the results per case and level, the separation of must-show documents per case, the causes of the lost documents by level and all query terms.

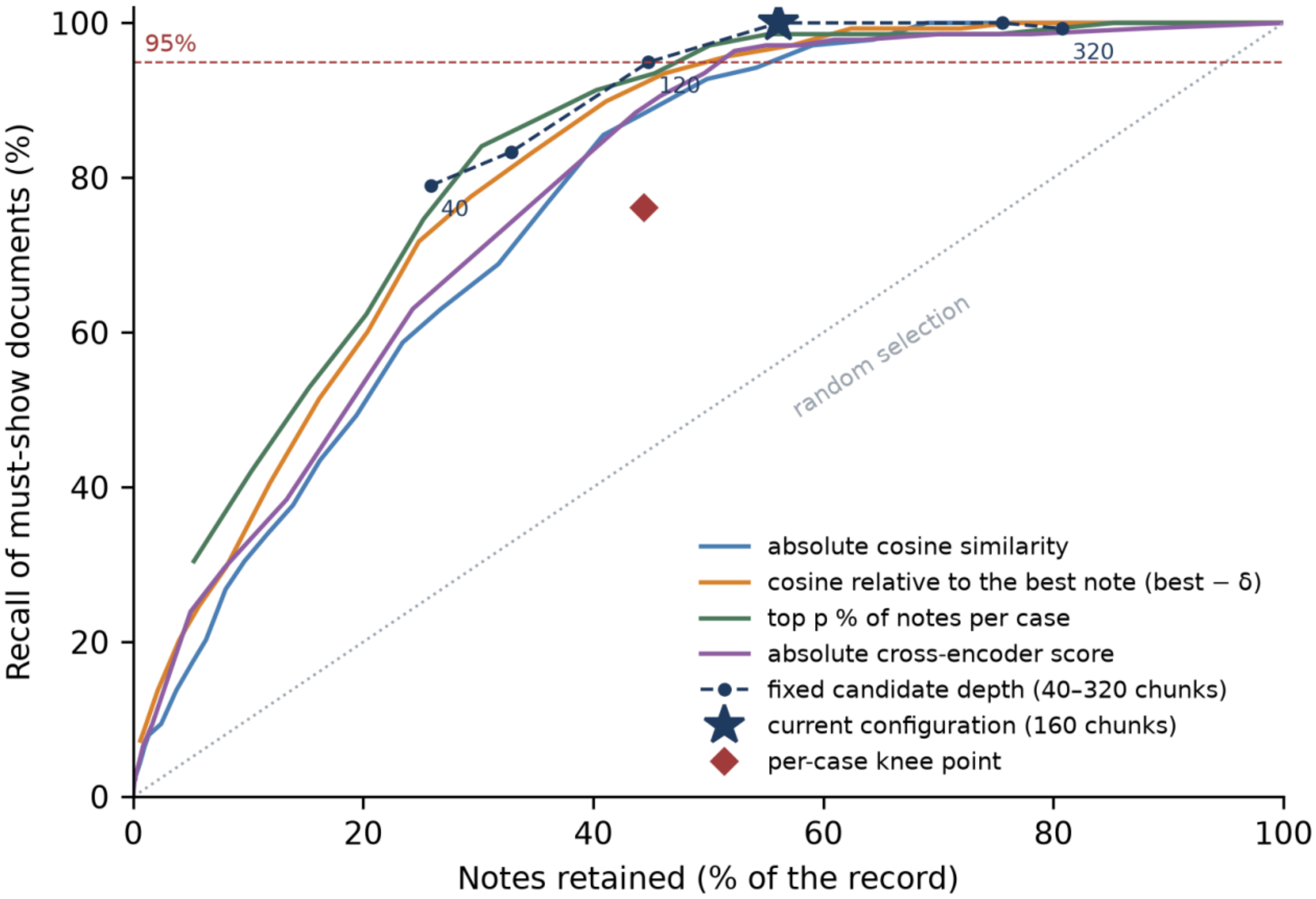

**Figure 5.** Recall of must-show documents against the proportion of notes retained by candidate retrieval, for score-threshold families and fixed candidate depths, pooled over the 21 cases. Each curve traces one threshold family over its range of levels; the star marks the current configuration (candidate depth of 160 chunks), and the numbers next to the dashed curve are candidate depths in chunks. The dotted line is the expected recall of a random selection of the same size, and the dashed horizontal line marks 95% recall.

None of the five modifications improved candidate retrieval (Additional file 3). Adding documentation-register query terms lost one must-show document at the current candidate depth, and 108 of the 209 added terms (52%) did not occur in the patient's record. Restricting the queries to terms that occur in the record also lost one must-show document, and combining the two lost two; the document lost by each single modification was a short echocardiogram or electrocardiogram report that dropped further in rank. Pseudo-relevance feedback from the patient's own record lost no must-show document but did not raise recall at any candidate depth that met the 95% gate; it helped only at the smallest depth, raising must-show recall at 40 chunks from 79.0% to 86.2% while the proportion of notes retained rose from 25.9% to 30.5%. The full incident report as the cross-encoder query left the candidate set unchanged at every depth from 40 to 160 chunks, because the cross-encoder only orders the pool that the fused ranking has selected. When the cross-encoder instead ranked every note in the record, the incident report separated must-show documents less well than the query terms (median AUC 0.84 vs 0.92), and the top 50% of notes per case retained 126 of the 138 must-show documents, compared with 134 for cosine similarity. The second cross-encoder separated them better with the incident report than with the query terms (0.90 vs 0.85) but retained 129 at the same level.

## Discussion

### *Principal findings*

In this preliminary study, an on-premises retrieval pipeline built on open-weight language models increased the estimated recall of must-show documents over the entire patient record from 20.6% for the initial prototype to 97.2% for the standard configuration. The largest gains came from letting the models read full documents and from combining two independently trained models of different lineage.

The step from the *Prototype* to the *Standard* configuration shows that architectural configuration and prompt design, rather than model scale, determined sensitivity. The behavioral prompt that achieves this recall contains no predefined vocabulary; it consists of a short set of abstract evaluation guidelines. Once this behavioral baseline was in place, further prompt variations within the same model family yielded no additional gains and did not resolve the tension between recall and precision. Because these findings rest on 21 cases, small control samples and a model-generated reference standard, they must be interpreted as tentative.

### *From rules and vocabularies to prompts*

Compared with the earlier hybrid architecture, a substantial layer of manual knowledge engineering is removed (Table 1) [5]. A schema-bound query generated from the incident narrative replaces clinical phrase vocabularies and proximity sub-vocabularies; a general-purpose multilingual embedding model replaces locally trained word vectors [18]; and an ensemble of two models replaces hand-crafted deterministic rules. Where explicit rules were reintroduced into the prompt, performance degraded: terminology expansion was neutral or harmful, and rules keyed to specific note types cost approximately 40 percentage points of recall. Intuitive rules written for one note type can thus cause false negatives in other note types, a risk that becomes visible only under structured reference-standard testing. Traditional hybrid pipelines required explicit rule blocks to handle negation and copied-forward text [5, 78, 79]. Neither required dedicated handling in the present architecture, although this must be verified on native Norwegian EHRs.

The core principles of thresholded concept searching nevertheless remain valid [5, 6]. An absolute score threshold instead of a fixed top-k raised document recall without an unmanageable number of false positives. Evidence is presented to the reviewer strictly as verbatim text, and all intermediate inputs and outputs are preserved in an append-only log for auditing. Our earlier field trial indicated that clinicians' acceptance of such tools depends on the transparency and verifiability of the processing chain [6]. What was previously a complex and fragile collection of explicit rules is condensed into a single behavioral prompt of approximately 400 words that can be reviewed by clinicians, yet validated, modified, and versioned like software source code. The role of domain expertise thereby shifts from vocabulary engineering to the construction of robust reference standards against which prompt variations can be tested.

### *Trade-offs in precision and processing time*

The main unresolved challenge is the tension between recall, precision, and throughput (Figure 3, Table 2). Every upstream stage must reduce the downstream load without discarding critical documents. Configurations that pass the 90% recall gate do so by enlarging the set of documents passed to the language models, which increases generation time and the risk of context dilution: long-context models retrieve information less reliably when it lies in the middle of long inputs [16]. A large, noisy candidate set therefore both slows execution and can degrade the quality of the synthesis. For patients with very long records, the fixed candidate depth also creates a potential bottleneck in which critical evidence could be lost before the language-model stage, a risk reflected in the conservative recall bound of 65.7%.

Figure 3 illustrates this trade-off. The standard configuration shows a mean of 54.6 notes per case, approximately one-third of the complete record, at a precision of 44.6%; more than half of the documents shown are thus not must-show. The extended profile raises the number to 78.7 notes and lowers precision to 30.9%. As visually demonstrated by the asymptotic flattening between the Standard and Extended profiles in Figure 3, case-level recall encounters a strict saturation point above 95%, yielding diminishing returns for denser document retrieval. Conversely, the configuration optimized for precision (*Fewest*, 71.5%) misses approximately 20% of must-show documents (recall of 78.8%), which is incompatible with safety-critical review. Processing time follows the same pattern. The standard profile takes a mean of 8.4 minutes per case. Enabling reasoning in the document-reading step introduces a prohibitive latency penalty, extending processing time to 20 minutes while paradoxically degrading case-level recall from 83.9% to 78.9% due to model overthinking during the synthesis stage. In clinical deployment, this combination of increased latency and reduced safety rules out real-time interaction and mandates asynchronous execution.

The error analysis of candidate retrieval explains why this stage cannot simply be cut harder. A score threshold did not reduce the number of documents passed on without losing must-show documents, because the scores, not the shape of the cut-off, were limiting. Must-show documents were well separated on average, but those lost first documented the patient's underlying condition rather than the incident itself, often indirectly, and half of the generated query terms never occurred in the record. The queries were phrased in the vocabulary of guidelines and quality indicators, such as goals of care, nutrition assessment and alcohol use disorder, whereas the records describe the same situations through findings, procedures and local abbreviations. This is the long-recognized vocabulary mismatch between queries and documents in a new form, and it recalls why ICCS relied on locally trained word vectors [5]. Unlike the threshold-based context stage, which raised recall (Results), a threshold at the candidate stage would also have to be calibrated per case, because similarity levels varied with the composition of the query, and the cases a deployed system will meet have not been seen before.

The contrast with the whole-document stage shows where the discriminating power lies. That stage reduced the candidates from a mean of 91.2 to 54.6 documents per case while retaining an estimated 97.2% of must-show documents; its discrimination rests on two large models that each read every document in full and judge it against the specific incident under behavioral rules. None of the cheaper approximations we tested reproduced this: query terms in the register of clinical documentation, queries restricted to terms that occur in the record and vocabulary drawn from the patient's own record did not improve candidate retrieval, and a small cross-encoder reading one chunk at a time against the full incident report separated must-show documents less well than it did with the query terms. As far as these tests show, what candidate retrieval lacks is, in effect, the judgment of the whole-document stage. Applying that judgment to every note, however, would make processing time grow with the length of the record rather than with the number of candidates; at approximately 3 seconds per document, a record of 1,000 notes would take about 50 minutes. With the computing resources of a single on-premises server, a generous fixed candidate depth therefore remains the safer design; its cost is processing time in the relevance stage rather than lost documents.

To resolve this bottleneck without reverting to rule-based architectures, future work will partly return to the filtering philosophy of the ICCS framework [5] by fine-tuning compact local cross-encoders. Building on our current implementation, we will explore how such models may act as high-precision semantic filters within or before the resource-intensive whole-document stage. However, introducing domain-specific fine-tuning presents an architectural trade-off, potentially reintroducing the localized customization that large language models were originally intended to circumvent. To balance this, we will investigate whether the pipeline’s primary model can successfully automate this adaptation by synthetically annotating historical cases, thereby creating a domain-specific training set to optimize these cross-encoders for aggressive candidate pruning without demanding manual engineering.

### *Architectural trade-offs in clinical concept searching*

The two approaches differ markedly in computational efficiency. A hybrid framework tailored to a narrow task, such as patient allergy detection, can analyze an entire EHR in 10 to 15 seconds at the point of care [5, 6]. The present pipeline requires approximately 3 seconds per document and a mean of 8.4 minutes per case, a 30- to 50-fold difference per record, and depends on substantial local GPU resources. The tasks, however, differ fundamentally in scope. The earlier architecture identified predefined clinical concepts, whereas the present pipeline must interpret open-ended incident narratives, write cited summaries, and suggest verdicts across diverse adverse event types.

Properly designed hybrid systems therefore remain the better choice for frequent, predefined clinical queries that require in-situ deployment within hospital infrastructure, where speed, low computational cost, and determinism are essential. Their main limitation is the development and maintenance cost of manual rule engineering for each new clinical domain, which precludes their use for open-ended incident review. General-purpose language-model pipelines greatly reduce this start-up cost, but they introduce the risk of alert fatigue because of low precision, and of automation bias if recall is communicated poorly to the clinician [54, 55]. Mitigating these risks requires explicit human oversight, verbatim evidence presentation, and complementary high-precision filtering. Because comprehensive manual record review takes hours of expert time, both architectures offer substantial operational advantages. Our data suggest that the methods are complementary: deterministic algorithms and compact learned components are suited to high-precision filtering of recurring clinical concepts, whereas large language models are needed for open-ended, complex clinical questions that would otherwise demand intensive knowledge engineering.

### *Whole-document context, infrastructure economics, and non-determinism*

Reading complete documents gives the model context that isolated chunks lack, including the chronological sequence of events, clinical intent, and the distinction between active findings and historical information carried forward. This is particularly important for discharge summaries, which were the main source of must-show evidence (Figure 2). Combining two open-weight models of different lineage markedly increased recall, whereas subtle prompt variations within one model did not. This suggests that judgment errors are strongly correlated within a single model across prompts but less correlated across independently trained models. In our data, the union of two medium-sized models also outperformed Qwen3.8-Flash-Next used alone (Table 2). A larger single model narrowed this gap: DeepSeek-V4.1-Flash alone approached the recall of the ensemble at a higher precision, but its case verdicts agreed with the authors' verdicts less often than those of Qwen3.8-27B. Document selection and case verdict thus favored different models, and the most favorable configuration in our measurements, identified post hoc, combined DeepSeek-V4.1-Flash's document selection with the verdict of Qwen3.8-27B (Table 2, row 26). On the on-premises server, which is also the intended deployment platform, the two models cannot be held in GPU memory at the same time. The combination would require unloading and reloading models between pipeline steps, which adds several minutes per case and rules it out for interactive use. The choice between a heterogeneous ensemble and a single larger model therefore depends as much on the memory available on the deployment hardware as on accuracy.

On LiveBench, Qwen3.8-27B scored approximately eight points below the best closed model [27], consistent with reports that the gap between open-weight and closed frontier models has narrowed to a matter of months [28, 29]. Benchmark rank did not predict performance on this task: DeepSeek-V4.1-Flash, the highest-scoring of the models run here, agreed less often with the authors' verdicts than Qwen3.8-27B (14 vs 18 of 21 cases at the same reasoning budget). For tasks in which the model extracts information from explicitly provided context rather than recalling facts, the limiting constraints are data privacy, stability of model weights, and infrastructure cost rather than raw model scale [35]. Local deployment also makes it economical to run the extensive, token-intensive configuration testing reported here, which would be costly under pay-per-token pricing (Table 3).

A remaining challenge for clinical integration is the non-determinism of reduced-precision GPU arithmetic. Even with greedy decoding and fixed seeds, floating-point operations on highly parallel hardware are non-associative, so outputs can vary with batch composition, kernel selection and hardware state [49–51]. Modern inference frameworks such as vLLM offer experimental batch-invariant modes [74], but these require backend support in the model's computation graph (for example, compatible attention kernels). Because the hybrid linear-attention architecture of our primary model is not supported by these modes, non-determinism across server restarts remains unresolved. Exact reproducibility was achieved within a server session by holding an exclusive GPU lock, but small differences in text and classifications occurred across restarts. For legal and clinical auditability, an operational deployment must therefore archive the exact text and highlighted sentences presented to the reviewer at the time of inference, rather than regenerating the interface state on demand.

### *Limitations of automated case verdicts*

The disagreement between the authors shows how difficult the case verdict is, even for experienced clinicians. The authors agreed on 19 of 21 binary verdicts but on only 13 of 21 when partly occurred was distinguished from occurred, and six of the eight differences lay on that boundary. Several incident reports concerned follow-up after discharge, where some measures were documented but perhaps not all, and what all should mean is rarely defined. Whether an incident is judged within one admission or across the whole course of care also changed the verdict in at least one case. Moreover, what counts as sufficient documentation depends on clinical culture, the legal framework and the division of responsibility between hospital and primary care, all of which differ between countries: the records reflect United States practice, whereas the incident reports were written for Norwegian review, and in one case the authors agreed that the incident had partly occurred under the practice reflected in the records but might not have occurred under Norwegian practice. Disagreement on graded verdicts therefore largely reflects genuine ambiguity rather than error. This supports a binary primary scale with written rationales, explicit statements of country context and time frame for reviewers and models alike, and treating the system's verdict as a suggestion to be weighed rather than a judgment.

### *Remaining barriers to clinical deployment*

While our results show that prompt-driven local open-weight pipelines can achieve high estimated recall (95.2–100.0% across gate-passing configurations; 97.2% in the Standard profile) without task-specific vocabulary or rule engineering, our experiments expose structural trade-offs across all evaluated models. Whereas rule-based systems such as ICCS offer sub-minute execution, deterministic output, and high precision for recurring, predefined concepts, shifting to concise behavioral prompts introduces distinct operational, statistical, and governance barriers. Although evaluated on local hardware, most of these limitations—including low precision at safety-critical recall, context dilution [16], non-determinism [49–51], and ambiguous case verdicts—are inherent to prompt-driven LLM architectures and would persist in cloud-hosted deployments. Rather than replacing deterministic architectures, these pipelines complement them on open-ended review tasks and require strict human oversight alongside architectural safeguards—such as verbatim evidence extraction, output archiving, and higher-precision filtering—for safe clinical deployment. Table 4 synthesizes these empirical limitations alongside the workflow and architectural safeguards required to address them.

**Table 4.** Empirical and operational barriers limiting the transition from deterministic rules to prompt-driven local LLM pipelines in patient-safety incident review.

| Barrier / Failure Mode | Empirical Evidence (Present Study) | Clinical & Governance Risk | Pipeline & Workflow Safeguard |
| --- | --- | --- | --- |
| **Low precision at safety-critical recall** | Across all configurations meeting the ≥90% must-show (Level 1b) recall gate, precision ranged from 30.9% to 51.5% (44.6% in the Standard profile; 46.1–78.7 documents shown per case across 3,411 notes), meaning roughly half or more of flagged candidates were false positives. | Reviewer burden and alert fatigue, increasing the risk that clinicians skim or dismiss true safety signals. | Position the pipeline strictly as an assistive triage tool under clinician review, display unedited verbatim spans for rapid verification, and pair with fine-tuned local cross-encoder filters or deterministic rules for recurring concepts. |
| **Inference latency on local hardware** | Full-document LLM screening required 6.4–11.5 minutes per case across evaluated configurations (8.4 minutes in the Standard profile, and 20.0 minutes when whole-document reasoning was enabled) on dual local server GPUs, versus 10–15 seconds for ICCS. | Throughput bottlenecks that rule out interactive, real-time screening during high-volume audits or long histories (e.g., 1,000 notes). | Execute multi-model screening asynchronously in batch queues and reserve hybrid rule-based systems for frequent, predefined queries at the point of care. |
| **Context dilution, truncation, and reasoning penalties** | Judging excerpts rather than full notes reduced primary-model recall from 83.9% to 73.6%, enabling reasoning during whole-document judgment degraded or failed to improve recall across tested models (83.9% to 78.9% for the primary model), and fixed candidate depths risked upstream bottlenecks in long records (conservative recall bounds 64.3–67.0% among gate-passing profiles). | Clinically decisive context buried inside lengthy notes is missed when text is truncated, diluted in the middle of long inputs, or degraded by model overthinking. | Enforce whole-document evaluation without reasoning in the document-filtering step and maintain a generous fixed candidate depth. |
| **Single-model blind spots and rule sensitivity** | Three of four evaluated primary models fell below the 90% recall gate when used alone (78.8–83.9%), requiring a heterogeneous two-family ensemble to reach 97.2% (whereas only the largest evaluated model reached 95.6% alone); adding prompt rules keyed to note types lowered recall from 86.2% to 46.4% (~40 percentage points). | Brittle coverage across diverse incident narratives if prompts include ad hoc note-type rules or rely on a single model family. | Combine independently trained model families for semantic breadth and rely on abstract behavioral guidelines rather than note-type-specific rules. |
| **Non-determinism across server restarts** | Although 30 of 30 judgments were reproduced within one server session under an exclusive GPU lock, across server restarts verdicts agreed in ~99% of cases and raw text in ~70% due to non-associative reduced-precision GPU arithmetic and limited batch-invariant kernel support. | Reduced reproducibility during medico-legal audits or retrospective quality reviews because hybrid linear-attention layers lack batch-invariant inference support. | Permanently archive the exact prompt, model weights, generated text, and highlighted sentence spans presented to the reviewer at inference time. |
| **Modest automated case-verdict reliability** | Suggested case verdicts agreed with clinician consensus in 14–18 of 21 cases across evaluated models and reasoning budgets (17 of 21, $\kappa = 0.39$, in the Standard profile vs. 16 of 21 for the majority-class baseline), and negative controls exposed citation and verdict anomalies. | Automation bias and false reassurance if reviewers defer to fluent verdicts—particularly for incidents involving omitted care or cross-jurisdictional norms. | Frame verdicts strictly as unverified suggestions, display unedited verbatim source sentences, and mandate human decision authority with logged override rationales. |
| **Preliminary evaluation and transferability uncertainty** | Validated on 21 English MIMIC intensive-care cases against a partially verified model-generated reference standard (69 of 138 must-show labels verified by authors; conservative recall bounds 64.3–67.0%). | Unverified calibration drift when migrating to native Norwegian EHR prose, local clinical abbreviations, and broader hospital specialties. | Conduct larger multi-case evaluations with expanded control strata and local prospective validation under hospital governance prior to rollout. |

### *Implications*

Taken together, these capabilities and limitations support a strict division of labor: the pipeline performs an exhaustive sweep of the record to isolate potential evidence, while the human expert retains sole decision-making authority over the extracted text. To counter automation bias [54, 55], the user interface must remain explicitly assistive: labels should describe concrete observations rather than abstract system confidence, evidence must be presented as unedited verbatim text, the case verdict must be framed as an unverified suggestion, and every reviewer override must be logged with a written justification [53]. For the evaluation of similar clinical informatics pipelines, our findings support three methodological practices: distinguishing descriptive clinical narrative from safety-critical, must-show evidence; estimating recall over the entire record with stratified random control samples; and running configuration comparisons within a single server session to exclude non-deterministic variation.

### *Limitations*

This preliminary study must be interpreted in light of several methodological and system-level limitations:

- **Sample size:** The small cohort of 21 cases limits statistical power. The suggested case verdict agreed with the authors' consensus verdict in 17 of 21 cases ($\kappa = 0.39$), compared with 16 of 21 for a simple majority-class baseline; the sample was too small to demonstrate a statistically significant advantage. Hyperparameters were tuned on pilot data from the same source, which may make the estimates optimistic. The error analysis and sensitivity testing of candidate retrieval and the tests of its modifications used the same 21 cases and are descriptive; the cause categories rest on the primary model's classification, which was checked automatically but not manually.
- **Model-generated reference standard:** The reference standard was generated by MedGemma 27B. The authors verified a case-stratified random sample of 69 of the 138 must-show labels and confirmed 94.2% by consensus. However, this verification was not blinded to the reference label or rationale, was performed by the system’s developers, and did not cover documents the reference model labeled as not must-show; reference-model false negatives, which would lower recall, therefore remain unassessed. An automated post hoc check of the reference model's rationales against the documents found statements that occurred only in other notes or admissions (36 of 507 claims, in 31 of 69 documents). The case verdicts were set by the authors with the reference model's verdict visible, which agreed with the final verdict in 20 of 21 cases and may have anchored the authors' judgments. Because MedGemma is derived from the Gemma model family, its errors may be correlated with those of the Gemma 4 ensemble member, and with those of MedGemma itself when it was evaluated as the second model (Table 2, row 9); recall for these configurations may therefore be overestimated.
- **Uncertainty in the recall estimate:** Recall over the entire record depends on small control samples. None of the 20 randomly selected never-retrieved notes was must-show, but with a sample this small, the conservative recall bound for the standard configuration is only 65.7%. Larger control strata are required to narrow this uncertainty.
- **Language and cohort transferability:** The evaluation used English-language intensive care records [36–39] paired with synthetic incident reports written for the evaluation. Performance may differ in other clinical settings, in other languages, and on real-world Norwegian clinical text and incident reports.

- **Hardware non-determinism:** The pipeline is not deterministic across server restarts. Even with greedy decoding and fixed seeds, floating-point reductions on parallel GPU hardware are non-associative [49–51]. Because the hybrid linear-attention architecture of the primary model is not supported by batch-invariant inference modes [74], raw text agreement across restarts is approximately 70%, and the deployed system must permanently archive the interface state presented at the time of inference.
- **Prompt and classification anomalies:** The negative controls exposed weaknesses in the synthesis prompt. For example, on a mismatched report describing a surfactant overdose in a newborn, the model correctly recognized in its reasoning that the event conflicted with the patient's clinical profile, yet returned the verdict "not covered" rather than "contradicted". In the same case, it cited non-actionable radiology notes merely because they contained negated mentions of the target concept. Explicit verdict definitions and tighter citation constraints will be incorporated into the prompt in future iterations.
- **No prospective field validation:** The evaluation was performed on static, retrospective data. The system has not yet been integrated into a live clinical environment, so user-dependent factors such as alert fatigue and automation bias in practice remain unmeasured.

### *Future work*

To address these limitations, the next phase is planned to comprise:

- an expanded 70-case evaluation with independent review by the two authors with pre-consensus inter-rater agreement recorded, measuring capture of clinically essential facts rather than whole documents, and providing explicit country context and incident time-frame guidance to both annotators and models;
- larger control samples to narrow the uncertainty of the recall estimates;
- optimized pre-filtering, prioritizing fine-tuned local cross-encoders as high-precision semantic filters to raise precision and reduce runtime [22];
- a prospective pilot study on real-world Norwegian medical records under local institutional governance; and
- a direct, head-to-head comparison between ICCS and the present pipeline on the original ICCS allergy task [5], comparing the hybrid machine-learning and rule-based framework with the language-model approach on an identical clinical problem.

## Conclusions

In 2023, we concluded that large language models were unsuitable for critical clinical use because of privacy constraints, computing costs, limited interpretability, and insufficient retrieval performance. This preliminary study suggests that recent open-weight models, combined with hybrid retrieval and verbatim attribution, can overcome several of these barriers for evidence retrieval in patient-safety incident review. Running entirely on premises, the pipeline achieved an estimated recall of 97.2% for must-show documents against a model-generated reference standard (conservative bound 65.7%), while ensuring that every piece of evidence shown to the reviewer is extracted verbatim from the electronic health record. The main sensitivity gains came from evaluating complete documents and combining two independently trained models of different lineage, whereas external terminology expansion was neutral or harmful and note-type-specific prompt rules degraded recall.

Comparing the two generations of clinical retrieval architectures highlights a clear operational trade-off. Legacy hybrid systems—combining domain-specific vocabularies, local embeddings, and deterministic rules—remain fast, highly precise, deterministic, and well suited for recurring, predefined concepts at the point of care, but require prohibitive manual engineering that does not scale to open-ended clinical questions. Conversely, an instruction-driven architecture built on local language models replaces thousands of vocabulary terms and rules with a concise, clinician-readable behavioral prompt and generalizes across diverse adverse event types. In its current form, however, this flexibility comes at the cost of lower precision (44.6% in the Standard profile; 30.9–51.5% across gate-passing configurations), substantial processing latency (mean 8.4 minutes per case), heavy local GPU requirements, and non-determinism across server restarts. Moreover, automated case verdicts showed only modest agreement with clinician adjudication (17 of 21 cases; $\kappa = 0.39$) and must therefore be treated strictly as unverified suggestions under human oversight.

The two paradigms are thus complementary rather than mutually exclusive: deterministic hybrid methods are preferable for narrow, high-frequency screening tasks, whereas local language-model pipelines enable auditable evidence retrieval for complex, open-ended review. Given the small cohort of 21 cases and reliance on a partially verified, model-generated reference standard, these findings are preliminary. Realizing the clinical potential of prompt-driven architectures will require pairing their broad semantic recall with higher-precision filtering, faster inference, and prospective validation on native hospital records.

## Abbreviations

AC1: Gwet's first-order agreement coefficient; AUC: area under the receiver operating characteristic curve; AWQ: activation-aware weight quantization; BM25: Okapi best matching 25; CI: confidence interval; EHR: electronic health record; EPJ: elektronisk pasientjournal (electronic health record); GPU: graphics processing unit; ICCS: Information System for Clinical Concept Searching; LLM: large language model; MDACE: MIMIC Documents Annotated with Code Evidence; MeSH: Medical Subject Headings; MIMIC: Medical Information Mart for Intensive Care; NLP: natural language processing; NVFP4: NVIDIA 4-bit floating point; RAG: retrieval-augmented generation; RRF: reciprocal rank fusion; STARD: Standards for Reporting of Diagnostic Accuracy Studies; TRIPOD-LLM: Transparent Reporting of a multivariable model for Individual Prognosis Or Diagnosis – Large Language Models; UMLS: Unified Medical Language System; WSS: work saved over sampling.

## Declarations

**Ethics approval and consent to participate:** This study used only de-identified data from the publicly available MIMIC-III and MIMIC-IV databases, accessed by a credentialed author under the PhysioNet Credentialed Health Data Use Agreement after completion of the required training in human subjects research. The creation of these databases was approved by the institutional review boards of Beth Israel Deaconess Medical Center and the Massachusetts Institute of Technology, which granted a waiver of informed consent because the data are de-identified [36, 37]. No data from patients at Sørlandet Hospital Trust or from any other Norwegian patients were collected or processed, and the preliminary reference standard was generated locally by the authors. Additional ethical approval and consent to participate were therefore not required.

**Consent for publication:** Not applicable.

**Availability of data and materials:**

- MIMIC-III, MIMIC-IV and MIMIC-IV-Note are available from PhysioNet to credentialed users [38, 39].

- The reference standard, including the author verification labels (document labels, evidence sentences and verdicts with rationales), is derived from MIMIC-III clinical notes and is not publicly available, because the PhysioNet Credentialed Health Data License and Data Use Agreement do not permit sharing the data with others [40]; the source data are available from PhysioNet to credentialed researchers.
- The prompts used in every step of the pipeline are provided verbatim in Additional file 2, following the recommendation to report prompts in studies of large language models [60].
- The LiveBench data and the scripts that produce the figures and tables are included as supplementary material. Additional file 3 contains the aggregate results of the error analysis of candidate retrieval, without note identifiers or note text.
- In accordance with the PhysioNet Data Use Agreement [40], the code used to produce the results will be deposited in a public repository upon peer-reviewed publication of this article. Until then, the Methods and Additional file 2 report the models, versions, parameters, settings and prompts needed to rebuild the pipeline.

**Competing interests:** The authors declare no competing interests.

**Funding:** This research was supported entirely by internal institutional funding from Sørlandet Hospital Trust. No external grants or commercial sponsors were involved.

**Authors' contributions:** GTB conceived and designed the study, designed the reference-standard protocol together with TOT, led the development of the system and the analyses, and drafted the manuscript. TOT contributed to the study design, designed the reference-standard protocol together with GTB, contributed to the clinical interpretation and revised the manuscript critically. Both authors performed the verification of the must-show labels, set the case verdicts, and read and approved the final manuscript.

**Use of generative AI:** Generative AI assistants (Claude Opus 5.5, Anthropic, through Claude Code and the Claude app; and Google) were used for software development, for the analysis and figure scripts, and for drafting and language editing of the manuscript. The open-weight models used within the pipeline and for the reference standard are described in the Methods. The authors reviewed, edited and verified all output and take full responsibility for the content of the publication.

**Acknowledgements:** The authors acknowledge the MIMIC database team and PhysioNet for providing the de-identified clinical notes used in this evaluation. We also thank the clinical and technical staff at Sørlandet Hospital Trust for internal review and institutional support.

## Additional files

**Additional file 1:** Full results for all 31 configurations (extended version of Table 2).

**Additional file 2:** Verbatim prompts for every step of the pipeline.

**Additional file 3:** Error analysis of candidate retrieval: notes retained and recall for every threshold family and level, per case; separation of must-show documents per case; causes of the lost relevant documents by level; results of the tested modifications; and all generated query terms with their language and whether they occur in the patient's record (XLSX).